\documentclass[11pt]{article}
\usepackage[preprint]{acl}
\usepackage{times,latexsym}
\usepackage[T1]{fontenc}
\usepackage[utf8]{inputenc}
\usepackage{graphicx,microtype,inconsolata,booktabs,amsmath,amssymb,enumitem}
\usepackage{tikz}
\title{Settle the Order First, Then Look:\\Teaching Vision--Language Models to\\Follow Action Order in Robot Instructions}
\author{Heejung Jwa \quad Minsu Oh \quad Seunghui Jwa \quad Yeo-Chan Yoon\thanks{Corresponding author.}\\
Department of Artificial Intelligence, Jeju National University}
\begin{document}
\maketitle
\begin{abstract}
When an instruction puts two actions in order, a robot must find the right object for each action. It is unclear whether vision--language models (VLMs) use an order that they can read. We ask five VLMs for both objects of 584 instructions such as \emph{Select the middle bear before selecting the right bear}. They find both for only 13.77\% on average and tend to choose the object in the main clause. Even when they read the order correctly from text alone, they often choose the wrong object with the photograph. We therefore propose two ways to settle the order first and then look. In Two steps, the model reads the text, then finds the object, without training. OrderFirst starts with the training data. We fix the order, have an instruction written for it and train the VLM on the result, so a single call is enough. Both raise accuracy on all five test sets, OrderFirst the most. On 768 instructions written freely by a language model, three existing VLMs find both for 6.34\% when asked directly, 26.00\% with Two steps and 76.40\% after OrderFirst. The preference for the main clause nearly disappears. We will release our code and data.
\end{abstract}
\begin{figure}[t]
\centering
\begin{tikzpicture}[x=4.4cm,y=2.936cm,font=\footnotesize\bfseries]
\node[inner sep=0pt,anchor=south west] at (0,0) {\includegraphics[width=4.4cm]{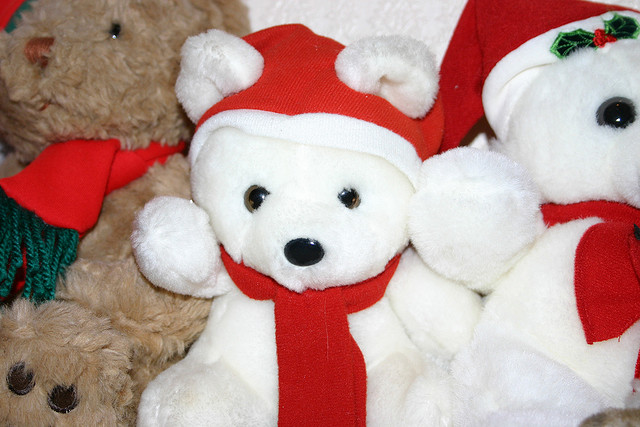}};
\draw[cyan!75!blue,line width=1.4pt] (.205,.014) rectangle (.843,.95);
\draw[violet!85!magenta,line width=1.4pt] (.694,.014) rectangle (.997,.997);
\node[fill=cyan!60!blue,text=white,inner sep=2pt,anchor=south] at (.40,1.015) {middle bear};
\node[fill=violet!85!magenta,text=white,inner sep=2pt,anchor=south] at (.85,1.015) {right bear};
\end{tikzpicture}
\smallskip

\small
\setlength{\tabcolsep}{3pt}
\begin{tabular*}{\linewidth}{@{\extracolsep{\fill}}llll@{}}
\toprule
Question & Direct & Two steps & OrderFirst\\
\midrule
\multicolumn{4}{@{}l}{Select “middle bear” \textbf{before} selecting “right bear”.}\\
\quad Which bear first? & middle $\checkmark$ & middle $\checkmark$ & middle $\checkmark$\\
\quad Which bear second? & middle $\times$ & right $\checkmark$ & right $\checkmark$\\
\addlinespace
\multicolumn{4}{@{}l}{Select “middle bear” \textbf{after} selecting “right bear”.}\\
\quad Which bear first? & middle $\times$ & right $\checkmark$ & right $\checkmark$\\
\quad Which bear second? & middle $\checkmark$ & middle $\checkmark$ & middle $\checkmark$\\
\bottomrule
\end{tabular*}
\caption{Two instructions that differ in one word, and the bear that Qwen3-VL 8B marks for each question. In Direct the model receives the instruction and the photograph together. It marks the middle bear all four times, so two answers are wrong. In Two steps the model first copies the description of the bear from the instruction and then looks for that bear. OrderFirst is the same model trained with our method. It answers in one call, like Direct, and all four answers are right. The photograph shows the boxes that it predicts.}
\label{fig:example}
\end{figure}

\section{Introduction}

A vision--language model (VLM) can take a photograph and an instruction and locate the object that a robot should act on. When the instruction puts two actions in order, however, VLMs often find the wrong object. Told to \emph{select the middle bear before selecting the right bear}, a model should mark the middle bear first and the right bear second. When \emph{before} becomes \emph{after}, the order reverses. We write 584 such instructions and ask for the first and for the second object. Five VLMs with 2B to 32B parameters find both for only 13.77\% of the instructions on average, and even the 32B model reaches only 23.97\%.

The Direct column of Figure~\ref{fig:example} shows how the models fail. The 8B and the 32B model of the Qwen3-VL series \citep{bai2025b} pick the middle bear all four times. Whatever the sentence means, they take the answer from \emph{select the middle bear}. We call a clause like this, which can stand alone as a command, the \emph{main clause}, and a clause like \emph{before} or \emph{after selecting the right bear} the \emph{temporal clause}. The models thus mostly choose the object in the main clause, even when the correct one is in the temporal clause.

Existing work leaves open whether a VLM that can read the order also uses it to choose an object. Studies of temporal order in language models use text alone \citep{kim-hwang-2025-counterfactual,yang-etal-2026-temporal}, so they test only reading. The benchmark TempVS adds images, but it asks about the order of events across an image sequence \citep{song2025tempvs}, not about the object that an instruction requests. In systems that turn an instruction into a formula or a program \citep{liu2023lang,gupta2023visual}, a language model reads, and a planner or vision models act.

We find that VLMs often do not use the order that they can read. From the text alone, the models read 53.56\% of the 584 instructions correctly. Even of these, they find both objects for only 21.46\% when they receive the photograph and the instruction together. We therefore propose to settle the order before looking for the object. Our first procedure, \textbf{Two steps}, needs no training. The model first reads the text and then looks for the object. On the instructions that it reads correctly, it now finds both objects for 89.24\%. When it misreads an instruction, it looks for the wrong object, so the share over all 584 instructions is lower, 48.73\%. This is still far above the 13.77\% without Two steps.

\begin{figure*}[t]
\centering
\begin{tikzpicture}[x=1cm,y=1cm,font=\footnotesize,
 vlm/.style={draw=black!65,fill=black!10,rounded corners=4pt,align=center,inner sep=2pt,minimum height=.95cm,minimum width=1.2cm},
 blue/.style={vlm,draw=blue!60!black,fill=blue!16},
 chip/.style={draw=orange!75!black,fill=orange!14,rounded corners=6pt,align=center,inner xsep=4pt,inner ysep=3pt},
 wide/.style={minimum width=1.55cm},
 stage/.style={draw=black!30,fill=white,rounded corners=3pt},
 num/.style={circle,fill=blue!60!black,text=white,font=\scriptsize\bfseries,inner sep=1.3pt,anchor=west},
 title/.style={font=\footnotesize\bfseries,anchor=west,inner sep=0pt},
 src/.style={draw=black!35,fill=black!4,rounded corners=2pt,font=\scriptsize,inner xsep=3pt,inner ysep=2pt},
 flow/.style={->,>=stealth,semithick,black!65},
 big/.style={->,>=stealth,line width=1.1pt,blue!60!black},
 lab/.style={font=\scriptsize,align=center,inner sep=1.5pt},
 tag/.style={font=\scriptsize\bfseries,text=white,inner sep=1.8pt,anchor=north west}]
\def\pic#1#2#3{\node[inner sep=0pt,anchor=north west] at (#1,#2) {\includegraphics[width=#3cm]{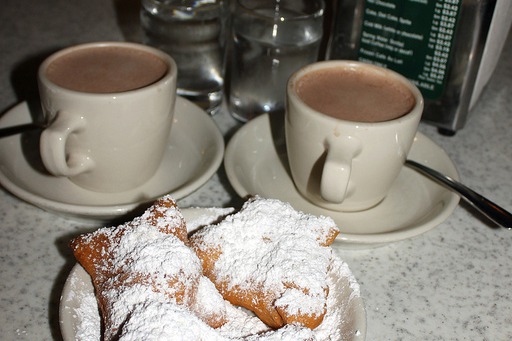}};}
\def\mark#1#2#3#4#5#6#7#8{\draw[#8] ({#1+#3*#4},{#2-.667*#3*#5}) rectangle ({#1+#3*#6},{#2-.667*#3*#7});}
\fill[blue!5,rounded corners=4pt] (7.5,1.72) rectangle (15.97,-.7);
\fill[blue!5,rounded corners=4pt] (0,-.6) rectangle (15.97,-5.02);
\node[align=left,anchor=west,inner sep=0pt] at (0,2.02) {\textbf{Instruction:} \emph{Only tap the mug on the right once you've tapped the mug on the left.} \textit{Which object is first?}};
\node[title] at (0,.85) {(a) Direct};
\node[chip,wide] at (.95,0) {instruction}; \node at (1.93,0) {$+$}; \pic{2.13}{.4}{1.2}
\node[vlm] (va) at (4.35,0) {\textbf{VLM}\\ read + locate};
\pic{5.6}{.5}{1.5}\mark{5.6}{.5}{1.5}{.553}{.166}{.826}{.627}{red,line width=1.5pt}
\node[tag,anchor=south west,fill=red!80!black] at (5.6,-.5) {wrong};
\draw[flow] (3.36,0)--(va.west); \draw[flow] (va.east)--(5.57,0);
\node[title,text=blue!55!black] at (7.7,1.42) {Our approach: settle the order first, then find the object};
\node[title] at (7.75,.85) {(b) Two steps: applied when the model is used};
\node[chip,wide] (cb) at (8.7,0) {instruction};
\node[vlm,minimum width=1.05cm] (vb) at (10.3,0) {\textbf{VLM}\\ read};
\node[chip,font=\scriptsize,inner xsep=1pt] (pb) at (11.54,0) {the mug\\ on the left}; \node at (12.2,0) {$+$}; \pic{12.33}{.33}{1.0}
\node[vlm,minimum width=.95cm] (wb) at (14.04,0) {\textbf{VLM}\\ locate};
\pic{14.66}{.42}{1.25}\mark{14.66}{.42}{1.25}{.067}{.115}{.353}{.548}{green!75!black,line width=1.5pt}
\node[tag,anchor=south west,fill=green!45!black] at (14.66,-.414) {correct};
\draw[flow] (cb)--(vb); \draw[flow] (vb)--(pb); \draw[flow] (13.35,0)--(wb.west); \draw[flow] (wb.east)--(14.64,0);
\node[title] at (.15,-1.05) {(c) OrderFirst: applied when the training data are made};
\draw[stage] (.15,-1.32) rectangle (3.55,-4.87);
\node[num] at (.25,-1.6) {1}; \node[title] at (.65,-1.6) {Fix the order};
\pic{.5}{-2.0}{2.7}
\mark{.5}{-2.0}{2.7}{.067}{.115}{.353}{.548}{blue!80!cyan,line width=1.6pt}\mark{.5}{-2.0}{2.7}{.553}{.166}{.826}{.627}{orange!90!black,line width=1.6pt}
\node[font=\footnotesize\bfseries,text=white,fill=blue!60!black,inner sep=2pt] at (.86,-2.38) {1};
\node[font=\footnotesize\bfseries,text=white,fill=orange!80!black,inner sep=2pt] at (2.17,-2.47) {2};
\node[lab,font=\footnotesize] at (1.85,-4.34) {\textcolor{blue!60!black}{\textbf{1}} left mug\\ \textcolor{orange!80!black}{\textbf{2}} right mug};
\draw[stage] (4.35,-1.32) rectangle (10.1,-3.2);
\node[num] at (4.45,-1.6) {2}; \node[title] at (4.85,-1.6) {Write an instruction for this order};
\node[align=left,anchor=west,text width=5.4cm,inner sep=0pt,font=\footnotesize\itshape] at (4.5,-2.23) {Only tap the mug on the right once you've tapped the mug on the left.};
\node[src,anchor=west] (s1) at (4.5,-2.93) {template}; \node[src,anchor=west] (s2) at ([xshift=2pt]s1.east) {free}; \node[src,anchor=west] (s3) at ([xshift=2pt]s2.east) {photo-swapped}; \node[src,anchor=west] (s4) at ([xshift=2pt]s3.east) {with a place};
\draw[stage] (4.35,-3.42) rectangle (10.1,-4.87);
\node[num] at (4.45,-3.7) {3}; \node[title] at (4.85,-3.7) {Answer from the order};
\node[align=left,anchor=west,inner sep=0pt] at (4.5,-4.33) {\textit{Which object is first?} $\rightarrow$ \textcolor{blue!60!black}{\textbf{1}}};
\pic{8.3}{-3.55}{1.7}\mark{8.3}{-3.55}{1.7}{.067}{.115}{.353}{.548}{blue!80!cyan,line width=1.6pt}
\draw[big] (3.55,-2.26)--(4.33,-2.26); \draw[big] (3.55,-4.14)--(4.33,-4.14);
\draw[stage] (10.9,-1.32) rectangle (15.85,-4.87);
\node[num] at (11,-1.6) {4}; \node[title] at (11.4,-1.6) {Train a single call};
\node[chip,wide] at (11.85,-2.4) {instruction}; \node at (12.78,-2.4) {$+$}; \pic{12.95}{-2.03}{1.1}
\node[blue,minimum width=1.25cm] (vd) at (15.05,-2.4) {\textbf{VLM}};
\draw[flow] (14.08,-2.4)--(vd.west);
\pic{14.3}{-3.4}{1.5}\mark{14.3}{-3.4}{1.5}{.067}{.115}{.353}{.548}{blue!80!cyan,line width=1.5pt}
\draw[flow] (vd.south)--(15.05,-3.38);
\node[lab,anchor=east,font=\footnotesize] at (14.2,-3.9) {the model learns to\\ return this box};
\draw[big] (10.1,-2.26)--(10.88,-2.26); \draw[big] (10.1,-4.14)--(10.88,-4.14);
\end{tikzpicture}
\caption{Direct and our two procedures, which settle the order before looking for the object. (a) Direct with Qwen3-VL 8B reads and locates in one call and marks the wrong mug. (b) Two steps first copies the description from the text and then locates it. (c) OrderFirst fixes the order of two objects before the instruction is written. The same fixed order gives the instruction and the answer. After training, the VLM is called as in (a).}
\label{fig:method}
\end{figure*}

Our second procedure, \textbf{OrderFirst}, makes training data specialized in the order of actions and trains an existing VLM on them (Figure~\ref{fig:method}). The data are made so that habits such as choosing the object in the main clause fail. Of two objects in a photograph, either one can come first. We choose this order and then have an instruction written for it, which can name the first object early or late, as in \emph{Tap the left mug first---sorry, make that last. Start with the right mug}. We also ask for both objects. Neither the photograph nor the place of an object in the sentence thus gives away the answer. To answer correctly, the VLM has to work out the order from the instruction and use it to find the object. The answer comes from the order that we chose, which the VLM never sees.

Both procedures are more accurate than asking directly on all five test sets, and OrderFirst is the best on each. On 768 \emph{free instructions}, which a language model wrote in varied wording about new photographs, the 2B, 4B and 8B models find both objects for 6.34\% on average when asked directly, 26.00\% with Two steps and 76.40\% with OrderFirst. On human instructions from DROID, a robot dataset not used for training, the shares are 4.30\%, 43.55\% and 65.59\%.

We ask three research questions.
\begin{itemize}[leftmargin=*,labelwidth=2.2em,align=left]\itemsep0pt\parskip0pt
\item[\textbf{RQ1}] When the order of two actions reverses, do VLMs change their choice or keep choosing the object in the same clause?
\item[\textbf{RQ2}] Do they fail because they misread the instruction, or because they do not use what they have read?
\item[\textbf{RQ3}] Can a VLM learn to follow the order in a single call, also on a dataset from a new domain that is not used for training?
\end{itemize}

\noindent Our contributions are:
\begin{enumerate}[leftmargin=*]\itemsep0pt\parskip0pt
\item We show that VLMs favor the object in the main clause instead of following the order of two actions (Section~\ref{sec:clause}).
\item We propose Two steps, in which the model first reads and then looks. It raises accuracy without training and shows that misreading is not the only cause of failure (Section~\ref{sec:reading}).
\item We propose OrderFirst, a procedure from making the training data to training the VLM. A single call is then enough, accuracy rises further on all five test sets, and the preference for the main clause nearly disappears (Sections~\ref{sec:train} and~\ref{sec:learn}).
\item We build a dataset on the order of actions and will release it with our code. It contains 768 free instructions and 3,440 instructions with fixed patterns, all with the correct order and boxes, 124 scenes from the robot dataset DROID in which we marked the two objects and their order, and 2,400 sentences for training (Section~\ref{sec:setup}).
\end{enumerate}

\section{Related work}

\paragraph{Temporal order.}
The order in which a sentence mentions two events can differ from the order in which they happen, and studies of children's comprehension separate the two \citep{blything2015}. We separate them as well, by varying the word and the position of the clause. Language models have been tested with counterfactual questions \citep{kim-hwang-2025-counterfactual} and changes in temporal wording \citep{yang-etal-2026-temporal}, but only on text. TempVS uses images but asks how events in a sequence are ordered \citep{song2025tempvs}. To see whether an order that is read correctly also guides the search for an object, we give the same model the same instruction with and without the photograph and compare the two.

\paragraph{Reading before acting.}
Work on following instructions in a scene studies which objects the words refer to \citep{long-etal-2016-simpler,suhr-artzi-2018-situated}. Our task adds the question of which of these objects comes first. In Lang2LTL, a language model turns navigation commands into temporal logic and a planner acts on it \citep{liu2023lang}. In visual programming, a language model writes a program and vision models carry it out \citep{gupta2023visual}. We split the task to find out whether a single VLM uses what it reads, and then train it so that the split is no longer needed.

\paragraph{Training a model on its own outputs.}
Language models have been trained on instructions that they wrote themselves \citep{wang2023selfinstruct} and on their own reasoning when it led to the right answer \citep{zelikman2022star}. Other work trains a model to give directly the answer that it reaches with a longer prompt \citep{snell2022} or with intermediate steps \citep{yu2024distilling}. However, when a longer procedure supplies the training answers, its errors enter them, and in our task the reading step often misreads the order. OrderFirst therefore takes the answers from the order that we fixed, not from the order that a model reads.
\section{Method}
\label{sec:method}

\subsection{Task}
\label{sec:task}

The input is an instruction and a photograph. The instruction puts two or more actions in order. We ask which object must be selected first or, in a separate question, which must be selected second. The output is a box around that object in the photograph. The two objects in \emph{Select the middle bear after selecting the right bear} have different roles in the sentence. The middle bear is in the main clause, and the right bear is in the temporal clause.

\textbf{Direct} is the usual way to use a VLM. The model receives the photograph, the instruction and the question together and returns the box (Figure~\ref{fig:method}a). Our two procedures below share one principle: settle the order first and look for the object second. Two steps applies it when the model is used, and OrderFirst when the training data are made.

\subsection{Two steps}
\label{sec:copy}

Two steps needs no training and also shows where Direct fails. One model does the task in two steps (Figure~\ref{fig:method}b).
\begin{enumerate}[leftmargin=*]\itemsep0pt\parskip0pt
\item \textbf{Read.} The model sees only the text. We ask which object must be selected first (or second), and it copies the description of this object, for example \emph{right bear}.
\item \textbf{Locate.} The model sees the photograph and only this description, and returns the location of the object.
\end{enumerate}
In the second step the model no longer sees the instruction. We never correct a wrong description, so errors in reading carry over.

\subsection{OrderFirst}
\label{sec:train}

OrderFirst is a procedure for training an existing VLM, and it starts with making the training data (steps 1 to 4 in Figure~\ref{fig:method}c). In the results, OrderFirst stands for a VLM trained in this way. It needs no separate reading step.

\paragraph{Training examples.}
\textbf{(1)}~For a photograph $I$ with two described objects, we draw at random which description comes first ($d_1$) and which second ($d_2$). \textbf{(2)}~An instruction $s$ is then written that expresses this order. \textbf{(3)}~Let $q_k$ be the question about the first ($k=1$) or the second ($k=2$) object. Its answer is the box $b_k$ of $d_k$. Either object can come first and either can be named first in $s$, so neither $I$ nor the position in $s$ gives away $b_k$. Because the order is known from (1), no reading error enters $b_k$.

The instructions come from four sources.
\begin{itemize}[leftmargin=*]\itemsep0pt\parskip0pt
\item \textbf{Templates} teach the basic contrast. They are the four sentences that start with \emph{Select X before} or \emph{after selecting Y} and with \emph{Before} or \emph{After selecting X, select Y}.
\item \textbf{Free sentences} add varied wording. A large language model sees the photograph with the two objects marked, together with the order, and writes requests in its own words. For each order, one request names the objects in this order and one names the later object first.
\item \textbf{Photo-swapped sentences} reuse a free sentence for another photograph. We replace its two descriptions with those of two objects in the new photograph.
\item \textbf{Sentences with a place} also say where an object goes, as in \emph{Put A in B, then close B}. The place can be the other object, so the model has to tell the object that is handled first from its destination.
\end{itemize}

\paragraph{Model.}
\textbf{(4)}~We train a VLM that consists of a vision encoder and a language model, here Qwen3-VL. The input is the same as in Direct, namely the photograph and the question $q_k$ with the instruction $s$. The output is the bounding box $b_k$, which marks the position of the correct object in the photograph. The language model writes it as text $y$ with four coordinates from 0 to 1000. We add no detection head and no new input. All pretrained weights stay fixed. We add low-rank adapters (LoRA; \citealp{hu2022lora}) to every layer of the language model, on the four projections of the attention (query, key, value, output) and the three of the feed-forward block. Each of these weight matrices $W$ becomes $W+\frac{\alpha}{\rho}BA$, where $A$ and $B$ have rank $\rho=64$ and are the only trained weights, and $\alpha=128$.

\paragraph{Objective.}
Let $\mathcal{B}$ be the examples $(I,x,y)$ of one optimization step, where $x$ is the text of the input, and let $\phi$ be the adapter weights. We minimize the cross-entropy of the answer tokens,
\begin{equation}
\mathcal{L}(\phi)=-\frac{\sum_{(I,x,y)\in\mathcal{B}}\sum_{t=1}^{|y|}\log p_\phi(y_t\mid I,x,y_{<t})}{\sum_{(I,x,y)\in\mathcal{B}}|y|}.
\label{eq:loss}
\end{equation}
Only the answer counts toward the loss, not the input. Both questions of an instruction are always in $\mathcal{B}$, so a model that ignores the question cannot succeed. $\mathcal{B}$ also contains examples of plain Locate, in which $x$ holds only one description, so that the model does not lose this ability.

\paragraph{Training.}
Each step uses four photographs with about ten examples each. We train for 3,000 steps with AdamW \citep{loshchilov2019adamw} at a learning rate of $10^{-4}$ and use the model after the last step. The adapters are then merged into the weights, and the VLM is used exactly like Direct. Appendix~\ref{app:train} gives all settings and the mixture of examples.
\section{Experimental setup}
\label{sec:setup}

\subsection{Test data}

Table~\ref{tab:data} lists our test sets. In all of them the photographs or instructions come from public datasets (details in Appendix~\ref{app:data}).

\begin{table}[t]
\centering\small
\setlength{\tabcolsep}{1.6pt}
\begin{tabular*}{\linewidth}{@{\extracolsep{\fill}}lrlll@{}}
\toprule
Set & Number & Photographs & RQ & Tables\\
\midrule
Before/after & 584 & 73, RefCOCO & 1--3 & \ref{tab:temporal}, \ref{tab:main}, \ref{tab:keep}\\
\quad PFN-PIC & 952 & 119, PFN-PIC & 1--3 & \ref{tab:keep}, \ref{tab:pfngap}\\
Free instructions & 768 & 73 + 119, as above & 2, 3 & \ref{tab:free}, \ref{tab:labels}\\
Eight kinds & 1,904 & 119, PFN-PIC & 2, 3 & \ref{tab:keep}, \ref{tab:language}, \ref{tab:humankinds}\\
DROID & 124 & 124, DROID & 3 & \ref{tab:free}\\
Household steps & 225 & none, ALFRED & 2 & \ref{tab:alfred}\\
3--4 objects & 224 & 320, COCO & 2 & \ref{tab:language}, \ref{tab:three}\\
\bottomrule
\end{tabular*}
\caption{Number of instructions and photographs in each test set, the research questions (RQ) that it serves, and the main tables with the results.}
\label{tab:data}
\end{table}

\paragraph{Before/after.}
RefCOCO contains descriptions that people wrote for individual objects in COCO photographs \citep{yu2016,lin-etal-2014-coco}. We use the 73 photographs in which two objects have descriptions that differ only in a position word, such as \emph{middle bear} and \emph{right bear}. With these descriptions we write the four kinds of instructions in Table~\ref{tab:temporal}, and also exchange the two descriptions, which gives $73\times4\times2=584$ instructions. The descriptions stand in quotation marks, as in Figure~\ref{fig:example}. For each one we ask for the first and, in a separate prompt, for the second object. We do the same for 119 photographs from PFN-PIC \citep{hatori2018english}, which gives $119\times4\times2=952$ instructions. PFN-PIC is a dataset for a robot arm that picks up objects. Its photographs show trays with many small objects, and we take the descriptions from the requests in the dataset, such as \emph{pick up the book next to the cup and put it in the top tray}.

\paragraph{Free instructions.}
The sentences above follow fixed patterns. To test other wordings, GPT-6.3 writes four instructions for each of the $73+119=192$ photographs above, two for each order of the two marked objects. One of the two mentions the later object first. An example is \emph{I'd like the slim green carton in the upper left compartment, but pass me the orange triangle above the red book first}. Only 211 of the 768 instructions contain the word \emph{before} or \emph{after}. When GPT-6.3 read the instructions in a separate request without being told the order, it gave the intended one for all 768. Three annotators each read the same 192 of the 768 instructions, and a re-review round improved the accuracy of their annotations. The majority of the three agreed with the intended order for 98.96\%. In 385 instructions the objects are mentioned in the order of the actions, and in 383 the later object comes first in the sentence (\emph{reversed}).

\paragraph{DROID.}
DROID contains recordings of robot arms in many homes and offices, with instructions written by people \citep{khazatsky2024droid}. It does not mark which objects an instruction names or in which order they are handled, so we add both. We search its instructions for sentences that act on one object and \emph{then} on another, such as \emph{Put the pen in the cup, place it on the table, then move the cup to the right}, and collect 250 scenes from different recording sessions. For each scene, four annotators saw the first frame and the instruction and drew a box around the object that is handled first and around the one that is handled second. We keep the 124 scenes in which the boxes of at least two annotators overlap by at least half for both objects. DROID tests new scenes and human wording and is not used for training. Its instructions name the objects in the order of the actions, and the reversed free instructions test the other case.

\paragraph{Other sets.}
On the PFN-PIC photographs we also use eight kinds of instructions that state the order in different ways, for example with a temporal clause, by giving turns, with a negation or with a correction (Table~\ref{tab:language}). Each kind comes in pairs of instructions that differ in a few words and require a different first object. \emph{Household steps} from ALFRED \citep{shridhar2020alfred} test reading without photographs. Each is one step of a household task that a person described for a robot, as in \emph{Remove the apple after heating it in the microwave} (Appendix~\ref{app:house}). A further set names three or four objects in COCO photographs (Appendix~\ref{app:three}).

\subsection{Training data}

The training photographs come from RefCOCO and PFN-PIC, and none of them is a test photograph. For the templates we use 4,000 RefCOCO photographs with two described objects of the same category. For 600 of them, GPT-6.3 also writes free sentences, four for each. After filtering (Appendix~\ref{app:train}), about 3,700 photographs remain for templates, and about 530 of the 600 for free sentences. From PFN-PIC we first leave out every photograph that closely resembles a test photograph and then use 796 photographs with 6,365 pairs of described objects. The boxes in the answers come from two sources. In RefCOCO, untrained VLMs find an object well from its description, so we use the box that the untrained model returns in Locate for this description. In PFN-PIC the objects are small and look alike, so we use the boxes that come with the dataset. Settings are chosen on separate development photographs.

\subsection{Models and procedures}

We use five models that are trained to follow instructions, Qwen3-VL 2B, 4B, 8B and 32B \citep{bai2025b} and Gemma 3 12B \citep{gemma2025}. The 32B model runs with 4-bit weights. We train Qwen3-VL 2B, 4B and 8B, each three times with different random seeds, and report the mean over the three runs. On PFN-PIC we leave out Gemma, because it does not locate objects precisely enough there (Appendix~\ref{app:robot}).

The baseline is \textbf{Direct}. Our procedures are \textbf{Two steps}, which uses the model without training, and \textbf{OrderFirst}, which trains it. OrderFirst uses the same prompt as Direct. Appendix~\ref{app:prompts} lists the prompts.

\subsection{Scoring}

All rules use the center of the box that the model returns. In the before/after set of RefCOCO, the annotated object whose center is nearest to this point counts as the choice of the model. On PFN-PIC the point must lie inside the annotated box of the correct object. For free instructions and DROID it must lie inside this box and also be nearer to the center of the correct object than to that of the other one. An answer that is not a box is wrong.

Our main measure is the share of instructions for which the model finds both objects, the first and the second. For the eight kinds we ask only for the first object, and a pair counts if this object is found for both instructions. Numbers in brackets are 95\% confidence intervals from 10,000 bootstrap samples of the photographs. Where there are eight kinds of instructions, we resample these as well. Means and differences are computed before rounding.
\section{Results}
\label{sec:results}

\subsection{VLMs favor the main clause (RQ1)}
\label{sec:clause}

\begin{table}[t]
\centering\small
\setlength{\tabcolsep}{3pt}
\begin{tabular}{@{}lrr@{}}
\toprule
Instruction & First object & Second object\\
\midrule
Select X before selecting Y & \textbf{91.92} & 7.26\\
Select X after selecting Y & 13.97 & \textbf{76.99}\\
Before selecting X, select Y & \textbf{93.01} & 4.25\\
After selecting X, select Y & 54.25 & \textbf{85.07}\\
\midrule
Mean with \emph{before} & \textbf{92.47} & 5.75\\
Mean with \emph{after} & 34.11 & \textbf{81.03}\\
\bottomrule
\end{tabular}
\caption{Before/after (RefCOCO): accuracy (\%) of Direct when we ask for the first or the second object. Each number is the mean over all five models (Qwen3-VL 2B, 4B, 8B, 32B and Gemma 3 12B). X and Y are descriptions such as \emph{middle bear}. Bold marks the cells in which the correct object is in the main clause.}
\label{tab:temporal}
\end{table}

\begin{table*}[t]
\centering\small
\setlength{\tabcolsep}{2.5pt}
\begin{tabular*}{\textwidth}{@{\extracolsep{\fill}}lrrrrrrrrrrr@{}}
\toprule
& \multicolumn{5}{c}{Accuracy per question, Direct} & \multicolumn{6}{c}{Both objects found}\\
\cmidrule(lr){2-6}\cmidrule(l){7-12}
& \multicolumn{3}{c}{\emph{select / selecting}} & \multicolumn{2}{c}{Gap, both \emph{select}} & \multicolumn{4}{c}{All 584 instructions} & \multicolumn{2}{c}{Read correctly}\\
\cmidrule(lr){2-4}\cmidrule(lr){5-6}\cmidrule(lr){7-10}\cmidrule(l){11-12}
Model & Main & Temporal & Gap & One \emph{you} & Two \emph{you} & Direct & Read & Two steps & Change & Direct & Two steps\\
\midrule
Q3 2B & 87.16 & 8.73 & 78.42 & 76.88 & 57.36 & 4.45 & 29.79 & 27.74 & 23.29 & 6.32 & 92.53 \\
Q3 4B & 88.01 & 15.24 & 72.77 & 53.77 & 49.66 & 9.25 & 64.38 & 57.71 & 48.46 & 14.10 & 89.63 \\
Q3 8B & 93.15 & 20.03 & 73.12 & 66.27 & 60.10 & 17.29 & 56.16 & 57.53 & 40.24 & 28.05 & 92.99 \\
Q3 32B & 95.03 & 25.51 & 69.52 & 67.64 & 54.11 & 23.97 & 54.28 & 52.05 & 28.08 & 38.49 & 94.64 \\
Gemma 12B & 70.38 & 30.14 & 40.24 & 32.36 & 32.19 & 13.87 & 63.18 & 48.63 & 34.76 & 20.33 & 76.42 \\
\midrule
Mean & 86.75 & 19.93 & 66.82 & 59.38 & 50.68 & 13.77 & 53.56 & 48.73 & 34.97 & 21.46 & 89.24 \\
\bottomrule
\end{tabular*}
\caption{Before/after (RefCOCO, 73 photographs, 584 instructions): results in \%, gaps and changes in points. Left: accuracy of Direct when the correct object is in the main or in the temporal clause, and the gap between the two. One \emph{you} is \emph{Select X after you select Y}, and two \emph{you} is \emph{You select X after you select Y}. Right: share of instructions for which the model finds both objects. Read is the share for which it copies both descriptions word for word from the text, and Two steps is the final share for which it finds both objects in the photograph. Change is Two steps minus Direct. Read correctly: only the instructions counted under Read. Q3 is Qwen3-VL.}
\label{tab:main}
\end{table*}

\paragraph{The choice does not follow the order.}
A model that follows the order should do equally well in every cell of Table~\ref{tab:temporal}. Instead, accuracy is high in only half of the cells. For the first object the models do well with \emph{before} (92.47\%) and poorly with \emph{after} (34.11\%), whereas for the second object it is the other way round (5.75\% and 81.03\%). In all accurate cells, the correct object is in the main clause (bold). 
On average, the accuracy of Direct is 86.75\% when the correct object is in the main clause and 19.93\% when it is in the temporal clause. The gap is 66.82 points [63.18, 70.10]. For 70.75\% of the instructions the models choose the object in the main clause both times, and for only 13.77\% they find both objects.

\paragraph{The gap remains when the verb form is the same.}
\phantomsection\label{sec:verb}
The models might simply choose the object after the word \emph{select}, because the temporal clause so far uses \emph{selecting}. We therefore write the instructions in two more ways. \emph{Select X after you select Y} has the same verb in both clauses, and \emph{You select X after you select Y} also has the same subject. The gap remains 59.38 points [55.99, 62.43] in the first case and 50.68 [47.26, 53.73] in the second (Table~\ref{tab:main}).

\paragraph{The preference also appears on PFN-PIC.}
Here Direct finds the correct object for 46.95\% of the questions when it is in the main clause and for 13.60\% when it is in the temporal clause, averaged over the Qwen3-VL models (Table~\ref{tab:pfngap}). The gap is 33.35 points [29.15, 37.53] and appears in all four models.

\subsection{Misreading is not the only cause (RQ2)}
\label{sec:reading}

A wrong choice alone does not show whether the models misread the instruction or fail to use it.

\paragraph{The models can use the word \emph{after}.}
On the household steps, 192 with \emph{before} and 33 with \emph{after}, the models find the earlier action in 99.48\% and 96.97\%. If the word \emph{after} is left blank, this drops to 6.06\% (Appendix~\ref{app:house}).

\paragraph{Direct fails even when the model can read the instruction.}
When they see only the text, the models copy both descriptions correctly, word for word, for 53.56\% of the instructions (Read in Table~\ref{tab:main}). If misreading were the only problem, Direct should also succeed on these instructions. Yet Direct finds both objects for only 21.46\% [19.78, 23.12] of them, and Two steps finds both for 89.24\% [84.44, 93.61]. A VLM that can read the order thus often does not use it when it answers in one call.

\paragraph{Two steps raises accuracy without training.}
Over all instructions, Two steps raises the share with both objects found from 13.77\% to 48.73\%, by 34.97 points [32.16, 37.57]. All five models improve, and with Two steps the 4B model reaches 57.71\%, far more than the 32B model in Direct (23.97\%). With three or four objects, a variant that reads by choosing raises accuracy from 44.74\% to 66.30\% (Appendix~\ref{app:three}).

\paragraph{Most remaining errors are errors in reading.}
Two steps still misses at least one object for 51.27\% of the instructions. For 45.14\% the model had misread the text, and for only 6.13\% it had read both descriptions correctly (Table~\ref{tab:errors}).

\paragraph{Models misread more often when they see the photograph.}
This is why Two steps reads without the photograph. When the same models copy the two descriptions, they read 50.11\% of the instructions correctly from the text alone, but only 24.71\% with the photograph (mean of the untrained 2B, 4B and 8B models, Table~\ref{tab:photo}). Even when they read both correctly with the photograph, Direct finds both objects for only 25.44\% [22.43, 28.54]. Writing the descriptions and then the box in one call is not enough either. This finds both for 32.71\%, and Two steps for 47.66\%.

\subsection{OrderFirst teaches the order (RQ3)}
\label{sec:learn}

\begin{table*}[t]
\centering\small
\setlength{\tabcolsep}{2.4pt}
\begin{tabular*}{\textwidth}{@{\extracolsep{\fill}}lrrrrrrrrrrrrrr@{}}
\toprule
& \multicolumn{11}{c}{Free instructions} & \multicolumn{3}{c}{DROID}\\
\cmidrule(lr){2-12}\cmidrule(l){13-15}
& \multicolumn{3}{c}{All 768} & \multicolumn{2}{c}{In order} & \multicolumn{2}{c}{Reversed} & \multicolumn{2}{c}{RefCOCO} & \multicolumn{2}{c}{PFN-PIC} & \multicolumn{3}{c}{All 124}\\
\cmidrule(lr){2-4}\cmidrule(lr){5-6}\cmidrule(lr){7-8}\cmidrule(lr){9-10}\cmidrule(lr){11-12}\cmidrule(l){13-15}
Model & Direct & Two & OF & Two & OF & Two & OF & Two & OF & Two & OF & Direct & Two & OF\\
\midrule
Q3 2B & 3.12 & 11.46 & \textbf{71.92} & 20.78 & \textbf{73.68} & 2.09 & \textbf{70.15} & 16.44 & \textbf{92.12} & 8.40 & \textbf{59.52} & 2.42 & 25.81 & \textbf{62.63} \\
Q3 4B & 3.78 & 32.55 & \textbf{78.30} & 58.70 & \textbf{78.70} & 6.27 & \textbf{77.89} & 47.95 & \textbf{96.46} & 23.11 & \textbf{67.16} & 4.03 & 52.42 & \textbf{65.59} \\
Q3 8B & 12.11 & 33.98 & \textbf{78.99} & 63.64 & \textbf{79.39} & 4.18 & \textbf{78.59} & 47.60 & \textbf{96.23} & 25.63 & \textbf{68.42} & 6.45 & 52.42 & \textbf{68.55} \\
\midrule
Mean & 6.34 & 26.00 & \textbf{76.40} & 47.71 & \textbf{77.26} & 4.18 & \textbf{75.54} & 37.33 & \textbf{94.94} & 19.05 & \textbf{65.03} & 4.30 & 43.55 & \textbf{65.59} \\
\bottomrule
\end{tabular*}
\caption{Free instructions and DROID: share (\%) of instructions for which the model finds both objects. Our procedures are Two (Two steps, no training) and OF (OrderFirst, mean of three runs). Bold marks the best result. In order: the 385 instructions that mention the earlier object first. Reversed: the other 383. RefCOCO and PFN-PIC split the free instructions by the source of the photograph (292 and 476). Q3 is Qwen3-VL.}
\label{tab:free}
\end{table*}

We compare Direct, Two steps and OrderFirst on five test sets: the free instructions, DROID, the eight kinds and before/after on RefCOCO and PFN-PIC (Tables~\ref{tab:free} and~\ref{tab:keep}). On all five, Two steps improves on Direct, and OrderFirst improves on both. Means are over the three trained models.

\paragraph{Training raises accuracy further.}
On the 768 free instructions, Direct finds both objects for 6.34\%, Two steps for 26.00\% and OrderFirst for 76.40\% [72.18, 80.54] (Table~\ref{tab:free}). Training thus adds 50.41 points [47.31, 53.52] to Two steps. This gain is at least 45.01 points for each model and appears on both sources of photographs.

\paragraph{The order of mention hardly matters.}
OrderFirst finds both objects for 77.26\% of the instructions that mention the objects in the order of the actions, and for 75.54\% of those that mention the later object first (In order and Reversed in Table~\ref{tab:free}). For Two steps the two shares are 47.71\% and 4.18\%.

\paragraph{OrderFirst also works on a new robot dataset.}
The scenes, the cameras and the human instructions of DROID all differ from the training data. Direct finds both objects for only 4.30\% of these instructions, Two steps for 43.55\% and OrderFirst for 65.59\% [59.32, 71.95] (Table~\ref{tab:free}). Training adds 22.04 points [16.13, 27.96].

\begin{table*}[t]
\centering\small
\setlength{\tabcolsep}{2.6pt}
\begin{tabular*}{\textwidth}{@{\extracolsep{\fill}}lrrrrrrrrrrrrr@{}}
\toprule
& \multicolumn{8}{c}{Before/after} & \multicolumn{3}{c}{Eight kinds} & \multicolumn{2}{c}{No order}\\
\cmidrule(lr){2-9}\cmidrule(lr){10-12}\cmidrule(l){13-14}
& \multicolumn{3}{c}{RefCOCO, both found} & \multicolumn{2}{c}{RefCOCO, clause gap} & \multicolumn{3}{c}{PFN-PIC, both found} & \multicolumn{3}{c}{PFN-PIC, pair found} & \multicolumn{2}{c}{RefCOCO, found}\\
\cmidrule(lr){2-4}\cmidrule(lr){5-6}\cmidrule(lr){7-9}\cmidrule(lr){10-12}\cmidrule(l){13-14}
Model & Direct & Two & OF & Direct & OF & Direct & Two & OF & Direct & Two & OF & Untrained & OF\\
\midrule
Q3 2B & 4.45 & 27.74 & \textbf{93.15} & 78.42 & \textbf{0.51} & 0.84 & 2.42 & \textbf{40.30} & 1.47 & 7.67 & \textbf{27.17} & \textbf{86.31} & 86.26 \\
Q3 4B & 9.25 & 57.71 & \textbf{90.18} & 72.77 & \textbf{0.23} & 2.63 & 9.87 & \textbf{42.82} & 5.15 & 15.13 & \textbf{33.82} & 88.99 & \textbf{89.32} \\
Q3 8B & 17.29 & 57.53 & \textbf{94.07} & 73.12 & \textbf{0.06} & 4.62 & 17.33 & \textbf{44.85} & 10.19 & 17.12 & \textbf{41.32} & 89.30 & \textbf{89.42} \\
\midrule
Mean & 10.33 & 47.66 & \textbf{92.47} & 74.77 & \textbf{0.27} & 2.70 & 9.87 & \textbf{42.66} & 5.60 & 13.31 & \textbf{34.10} & 88.20 & \textbf{88.33} \\
\bottomrule
\end{tabular*}
\caption{The other test sets (\%, gap in points). Two and OF are our procedures, as in Table~\ref{tab:free}. Bold marks the best result. Clause gap: accuracy when the correct object is in the main clause minus accuracy when it is in the temporal clause, as in Table~\ref{tab:main}. A gap of 0 means no preference. Eight kinds are pairs of instructions that express the order in eight ways (Table~\ref{tab:language}). Pair found: the model finds the first object for both instructions of a pair. No order tests plain locating: the model gets only the description of one object, and Found is the share of 1,308 descriptions on 444 other photographs for which its box overlaps the annotated one by at least half (intersection over union).}
\label{tab:keep}
\end{table*}

\begin{table}[!t]
\centering\small
\setlength{\tabcolsep}{2pt}
\begin{tabular*}{\linewidth}{@{\extracolsep{\fill}}lrrrrr@{}}
\toprule
& \multicolumn{4}{c}{Free instructions} & Before/\\
\cmidrule(lr){2-5}
Training & All & Rev. & RefC. & PFN & after\\
\midrule
None (Direct) & 3.78 & 1.04 & 8.22 & 1.05 & 9.25 \\
\midrule
Own two steps & 25.52 & 3.66 & 45.21 & 13.45 & 62.33 \\
Templates only & 28.65 & 26.37 & 56.16 & 11.76 & 92.12 \\
Free sentences only & 58.59 & 56.66 & 95.21 & 36.13 & 90.58 \\
RefCOCO boxes & 46.09 & 45.69 & 96.23 & 15.34 & 90.92 \\
Known order & 56.25 & 53.61 & 93.38 & 33.47 & 91.78 \\
\midrule
Own boxes & 69.14 & 68.93 & 96.92 & 52.10 & 91.44 \\
OrderFirst & 78.30 & 77.89 & 96.46 & 67.16 & 90.18 \\
\bottomrule
\end{tabular*}
\caption{Qwen3-VL 4B with different training data: share (\%) of instructions for which it finds both objects. The first row is the untrained model. The five middle rows use only RefCOCO photographs, a lower LoRA rank and fewer steps (Appendix~\ref{app:train}). Known order combines templates and free sentences. The last two rows use all training data, with PFN-PIC boxes from the model (Own boxes) or from the dataset (OrderFirst). Known order and OrderFirst are means of three runs. Rev.: reversed. RefC., PFN: RefCOCO, PFN-PIC.}
\label{tab:labels}
\end{table}

\paragraph{The preference for the main clause nearly disappears.}
On the before/after set of RefCOCO, OrderFirst finds both objects for 92.47\%, against 47.66\% with Two steps, and the gap between the clauses falls from 74.77 points in Direct to 0.27 (Table~\ref{tab:keep}). It does equally well when both clauses use \emph{you select}, which the templates do not contain (92.43\%).

On PFN-PIC, OrderFirst finds both objects for 42.66\% of the instructions with \emph{before} and \emph{after}, against 9.87\% with Two steps. On the eight kinds of instructions, it finds the first object for both instructions in 34.10\% of the pairs, against 13.31\%. The hardest kind is the chain (21.66\%, Table~\ref{tab:humankinds}).

OrderFirst does not forget how to find single objects. Given only the description of one object, it finds 88.33\%, and the untrained models find 88.20\% (No order in Table~\ref{tab:keep}). The order also no longer costs accuracy. On before/after it finds both objects as often as when it is given the correct descriptions, for 92.47\% and 91.63\% on RefCOCO, and for 42.66\% and 42.77\% on PFN-PIC (Table~\ref{tab:given}). With correct descriptions, training hardly changes accuracy on RefCOCO and DROID, so the gain there comes from the order. On PFN-PIC, training also improves locating.

\paragraph{The known order avoids wrong answers.}
Table~\ref{tab:labels} changes the training data of the 4B model. If the answers come from its own Two steps, it learns its misreadings too and reaches only 25.52\%. If the answers come from the order that we fixed, the same model reaches 56.25\%, which is 30.73 points [27.08, 34.46] more.

\paragraph{Varied sentences matter.}
\emph{Templates only} and \emph{Free sentences only} both do well on before/after (92.12\% and 90.58\%). On the free instructions (column \emph{All}), templates give only 28.65\%, because they have just four patterns, while free sentences give 58.59\%.

\paragraph{More scenes and accurate boxes raise accuracy further.}
With all training data, the model reaches 69.14\% even with its own boxes on PFN-PIC (Own boxes). With the boxes of the dataset, OrderFirst reaches 78.30\%. The own boxes add no new information on locations, yet give 52.10\% on PFN-PIC, against 23.11\% for Two steps. Annotated boxes on RefCOCO (RefCOCO boxes) add little there (96.23\% against 93.38\%).
\section{Conclusion}

When an instruction puts two actions in order, VLMs with 2B to 32B parameters tend to choose the object in the main clause for both actions (RQ1). Misreading is not the only cause, because the models also fail on most instructions that they read correctly from the text alone (RQ2). Settling the order first solves much of the problem. Two steps does so without training, and OrderFirst builds it into the model, with higher accuracy on all five test sets (RQ3).
\section*{Limitations}

Our training covers three sizes of one model series, two objects in each instruction and robot photographs from one dataset. The free sentences for training and the free instructions for testing describe different photographs but are written by the same language model, whereas the instructions of DROID are written by people. We study the order of actions, not other meanings such as conditions, and long chains remain hard. We measure whether the correct object is located, which does not guarantee a successful grasp. The public datasets may have been part of the pretraining data of the models.

\section*{Ethical considerations}

We use public datasets, whose photographs and descriptions can contain sensitive information. We will release our code, our instructions with their order, the boxes that our annotators drew and photo identifiers. We do not redistribute the original photographs, which remain with their providers. Four graduate students marked the objects in the robot photographs, three of them also checked the instructions, and all were paid for this work. We did not operate a robot, so the results do not establish safety in use.

\section*{Use of AI tools}

GPT-6.3 wrote the free sentences for training and the free instructions for testing and checked the order of the latter, as described in Section~\ref{sec:setup}. We also used the generative AI tools OpenAI Codex and Anthropic Claude to assist with development, data analysis, and drafting and editing the manuscript, including grammar checks. The authors reviewed all content and take full responsibility for the paper.

\section*{Photo credits}

Figures~\ref{fig:example} and~\ref{fig:method} show COCO photographs with our markings, used under \href{https://creativecommons.org/licenses/by/2.0/}{CC BY 2.0}. The bear photograph is COCO image 536823 (Flickr photo 83406136). The photograph of the mugs is COCO image 164001 (\href{https://www.flickr.com/photos/prayitnophotography/6998851133/}{Flickr photo 6998851133} by prayitnophotography), which we cropped.
\bibliography{papers}

\begin{thebibliography}{28}
\providecommand{\natexlab}[1]{#1}

\bibitem[{Bai et~al.(2025{\natexlab{a}})Bai, Cai, Chen et~al.}]{bai2025b}
Shuai Bai, Yuxuan Cai, Ruizhe Chen, et~al. 2025{\natexlab{a}}.
\newblock \href {https://arxiv.org/abs/2511.21631} {{Qwen3-VL} technical
  report}.
\newblock \emph{Preprint}, arXiv:2511.21631.

\bibitem[{Bai et~al.(2025{\natexlab{b}})Bai, Chen, Liu et~al.}]{bai2025a}
Shuai Bai, Keqin Chen, Xuejing Liu, et~al. 2025{\natexlab{b}}.
\newblock \href {https://arxiv.org/abs/2502.13923} {{Qwen2.5-VL} technical
  report}.
\newblock \emph{Preprint}, arXiv:2502.13923.

\bibitem[{Blything et~al.(2015)Blything, Davies, and Cain}]{blything2015}
Liam~P. Blything, Robert Davies, and Kate Cain. 2015.
\newblock \href {https://doi.org/10.1111/cdev.12412} {Young children's
  comprehension of temporal relations in complex sentences: The influence of
  memory on performance}.
\newblock \emph{Child Development}, 86(6):1922--1934.

\bibitem[{Cui et~al.(2026)Cui, Yang, Lin, Feng, and Chen}]{cui2026}
Enhao Cui, Junzhi Yang, Yaoshun Lin, Yuhan Feng, and Zijian Chen. 2026.
\newblock \href {https://arxiv.org/abs/2611.14060} {Where do vision-language
  models get left and right? position-code counterfactuals in {Qwen2.5-VL},
  {Qwen3-VL} and {InternVL3}}.
\newblock \emph{Preprint}, arXiv:2611.14060.

\bibitem[{Dettmers et~al.(2023)Dettmers, Pagnoni, Holtzman, and
  Zettlemoyer}]{dettmers2023qlora}
Tim Dettmers, Artidoro Pagnoni, Ari Holtzman, and Luke Zettlemoyer. 2023.
\newblock \href {https://arxiv.org/abs/2305.14314} {{QLoRA}: Efficient
  finetuning of quantized {LLMs}}.
\newblock In \emph{Advances in Neural Information Processing Systems},
  volume~36.

\bibitem[{Dwork et~al.(2001)Dwork, Kumar, Naor, and Sivakumar}]{dwork2001}
Cynthia Dwork, Ravi Kumar, Moni Naor, and D.~Sivakumar. 2001.
\newblock \href
  {https://research.ibm.com/publications/rank-aggregation-methods-for-the-web}
  {Rank aggregation methods for the web}.
\newblock In \emph{Proceedings of the 10th International Conference on World
  Wide Web}, pages 613--622. ACM.

\bibitem[{{Gemma Team}(2025)}]{gemma2025}
{Gemma Team}. 2025.
\newblock \href {https://arxiv.org/abs/2503.19786} {{Gemma 3} technical
  report}.
\newblock \emph{Preprint}, arXiv:2503.19786.

\bibitem[{Gupta and Kembhavi(2023)}]{gupta2023visual}
Tanmay Gupta and Aniruddha Kembhavi. 2023.
\newblock \href {https://arxiv.org/abs/2211.11559} {Visual programming:
  Compositional visual reasoning without training}.
\newblock In \emph{Proceedings of the IEEE/CVF Conference on Computer Vision
  and Pattern Recognition}, pages 14953--14962.

\bibitem[{Hatori et~al.(2018)Hatori, Kikuchi, Kobayashi, Takahashi, Tsuboi,
  Unno, Ko, and Tan}]{hatori2018english}
Jun Hatori, Yuta Kikuchi, Sosuke Kobayashi, Kuniyuki Takahashi, Yuta Tsuboi,
  Yuya Unno, Wilson Ko, and Jethro Tan. 2018.
\newblock \href {https://arxiv.org/abs/1710.06280} {Interactively picking
  real-world objects with unconstrained spoken language instructions}.
\newblock In \emph{IEEE International Conference on Robotics and Automation},
  pages 3774--3781.

\bibitem[{Hu et~al.(2022)Hu, Shen, Wallis, Allen-Zhu, Li, Wang, Wang, and
  Chen}]{hu2022lora}
Edward~J. Hu, Yelong Shen, Phillip Wallis, Zeyuan Allen-Zhu, Yuanzhi Li, Shean
  Wang, Lu~Wang, and Weizhu Chen. 2022.
\newblock \href {https://arxiv.org/abs/2106.09685} {{LoRA}: Low-rank adaptation
  of large language models}.
\newblock In \emph{International Conference on Learning Representations}.

\bibitem[{Khazatsky et~al.(2024)Khazatsky, Pertsch, Nair, Balakrishna, Dasari,
  Karamcheti, Nasiriany, Srirama, Chen, Ellis, Fagan, Hejna, Itkina, Lepert,
  Ma, Miller, Wu, Belkhale, Dass, Ha, Jain, Lee, Lee, Memmel, Park,
  Radosavovic, Wang, Zhan, Black, Chi, Hatch, Lin, Lu, Mercat, Rehman, Sanketi,
  Sharma, Simpson, Vuong, Walke, Wulfe, Xiao, Yang, Yavary, Zhao, Agia, Baijal,
  Castro, Chen, Chen, Chung, Drake, Foster, Gao, Herrera, Heo, Hsu, Hu,
  Jackson, Le, Li, Lin, Ma, Maddukuri, Mirchandani, Morton, Nguyen, O'Neill,
  Scalise, Seale, Son, Tian, Tran, Wang, Wu, Xie, Yang, Yin, Zhang, Bastani,
  Berseth, Bohg, Goldberg, Gupta, Gupta, Jayaraman, Lim, Malik,
  Martín-Martín, Ramamoorthy, Sadigh, Song, Wu, Yip, Zhu, Kollar, Levine, and
  Finn}]{khazatsky2024droid}
Alexander Khazatsky, Karl Pertsch, Suraj Nair, Ashwin Balakrishna, Sudeep
  Dasari, Siddharth Karamcheti, Soroush Nasiriany, Mohan~Kumar Srirama,
  Lawrence~Yunliang Chen, Kirsty Ellis, Peter~David Fagan, Joey Hejna, Masha
  Itkina, Marion Lepert, Yecheng~Jason Ma, Patrick~Tree Miller, Jimmy Wu,
  Suneel Belkhale, Shivin Dass, and 79 others. 2024.
\newblock \href {https://doi.org/10.15607/RSS.2024.XX.120} {{DROID}: A
  large-scale in-the-wild robot manipulation dataset}.
\newblock In \emph{Proceedings of Robotics: Science and Systems}, Delft,
  Netherlands.

\bibitem[{Kim and Hwang(2025)}]{kim-hwang-2025-counterfactual}
Jongho Kim and Seung-won Hwang. 2025.
\newblock \href {https://doi.org/10.18653/v1/2025.acl-short.97}
  {Counterfactual-consistency prompting for relative temporal understanding in
  large language models}.
\newblock In \emph{Proceedings of the 63rd Annual Meeting of the {A}ssociation
  for {C}omputational {L}inguistics (Volume 2: Short Papers)}, pages
  1210--1225, Vienna, Austria. Association for Computational Linguistics.

\bibitem[{Lin et~al.(2014)Lin, Maire, Belongie, Hays, Perona, Ramanan,
  Doll{\'a}r, and Zitnick}]{lin-etal-2014-coco}
Tsung-Yi Lin, Michael Maire, Serge Belongie, James Hays, Pietro Perona, Deva
  Ramanan, Piotr Doll{\'a}r, and C.~Lawrence Zitnick. 2014.
\newblock \href {https://doi.org/10.1007/978-3-319-10602-1_48} {Microsoft
  {COCO}: Common objects in context}.
\newblock In \emph{Computer Vision -- ECCV 2014}, pages 740--755. Springer.

\bibitem[{Liu et~al.(2023)Liu, Yang, Idrees, Liang, Schornstein, Tellex, and
  Shah}]{liu2023lang}
Jason~Xinyu Liu, Ziyi Yang, Ifrah Idrees, Sam Liang, Benjamin Schornstein,
  Stefanie Tellex, and Ankit Shah. 2023.
\newblock \href {https://proceedings.mlr.press/v229/liu23d.html} {Grounding
  complex natural language commands for temporal tasks in unseen environments}.
\newblock In \emph{Proceedings of the 7th Conference on Robot Learning}, volume
  229 of \emph{Proceedings of Machine Learning Research}, pages 1084--1110.
  PMLR.

\bibitem[{Long et~al.(2016)Long, Pasupat, and Liang}]{long-etal-2016-simpler}
Reginald Long, Panupong Pasupat, and Percy Liang. 2016.
\newblock \href {https://doi.org/10.18653/v1/P16-1138} {Simpler
  context-dependent logical forms via model projections}.
\newblock In \emph{Proceedings of the 54th Annual Meeting of the {A}ssociation
  for {C}omputational {L}inguistics (Volume 1: Long Papers)}, pages 1456--1465,
  Berlin, Germany. Association for Computational Linguistics.

\bibitem[{Loshchilov and Hutter(2019)}]{loshchilov2019adamw}
Ilya Loshchilov and Frank Hutter. 2019.
\newblock \href {https://arxiv.org/abs/1711.05101} {Decoupled weight decay
  regularization}.
\newblock In \emph{International Conference on Learning Representations}.

\bibitem[{Ma et~al.(2025)Ma, Chen, Zhang, Chou, Chen, de~Melo, and
  Yuille}]{ma2025}
Wufei Ma, Haoyu Chen, Guofeng Zhang, Yu-Cheng Chou, Jieneng Chen, Celso~M.
  de~Melo, and Alan Yuille. 2025.
\newblock \href
  {https://openaccess.thecvf.com/content/ICCV2025/papers/Ma_3DSRBench_A_Comprehensive_3D_Spatial_Reasoning_Benchmark_ICCV_2025_paper.pdf}
  {{3DSRBench}: A comprehensive {3D} spatial reasoning benchmark}.
\newblock In \emph{Proceedings of the IEEE/CVF International Conference on
  Computer Vision}.

\bibitem[{Pezeshkpour and Hruschka(2024)}]{pezeshkpour-hruschka-2024-large}
Pouya Pezeshkpour and Estevam Hruschka. 2024.
\newblock \href {https://doi.org/10.18653/v1/2024.findings-naacl.130} {Large
  language models sensitivity to the order of options in multiple-choice
  questions}.
\newblock In \emph{Findings of the {A}ssociation for {C}omputational
  {L}inguistics: {NAACL} 2024}, pages 2006--2017, Mexico City, Mexico.
  Association for Computational Linguistics.

\bibitem[{Shridhar et~al.(2020)Shridhar, Thomason, Gordon, Bisk, Han, Mottaghi,
  Zettlemoyer, and Fox}]{shridhar2020alfred}
Mohit Shridhar, Jesse Thomason, Daniel Gordon, Yonatan Bisk, Winson Han,
  Roozbeh Mottaghi, Luke Zettlemoyer, and Dieter Fox. 2020.
\newblock \href {https://arxiv.org/abs/1912.01734} {{ALFRED}: A benchmark for
  interpreting grounded instructions for everyday tasks}.
\newblock In \emph{Proceedings of the IEEE/CVF Conference on Computer Vision
  and Pattern Recognition}, pages 10737--10746.

\bibitem[{Snell et~al.(2022)Snell, Klein, and Zhong}]{snell2022}
Charlie Snell, Dan Klein, and Ruiqi Zhong. 2022.
\newblock \href {https://arxiv.org/abs/2209.15189} {Learning by distilling
  context}.
\newblock \emph{Preprint}, arXiv:2209.15189.

\bibitem[{Song et~al.(2025)Song, Du, Paperno, and Gatt}]{song2025tempvs}
Yingjin Song, Yupei Du, Denis Paperno, and Albert Gatt. 2025.
\newblock \href {https://doi.org/10.18653/v1/2025.findings-acl.1248} {Burn
  after reading: Do multimodal large language models truly capture order of
  events in image sequences?}
\newblock In \emph{Findings of the Association for Computational Linguistics:
  ACL 2025}, pages 24316--24342. Association for Computational Linguistics.

\bibitem[{Suhr and Artzi(2018)}]{suhr-artzi-2018-situated}
Alane Suhr and Yoav Artzi. 2018.
\newblock \href {https://doi.org/10.18653/v1/P18-1193} {Situated mapping of
  sequential instructions to actions with single-step reward observation}.
\newblock In \emph{Proceedings of the 56th Annual Meeting of the {A}ssociation
  for {C}omputational {L}inguistics (Volume 1: Long Papers)}, pages 2072--2082,
  Melbourne, Australia. Association for Computational Linguistics.

\bibitem[{Wang et~al.(2023)Wang, Kordi, Mishra, Liu, Smith, Khashabi, and
  Hajishirzi}]{wang2023selfinstruct}
Yizhong Wang, Yeganeh Kordi, Swaroop Mishra, Alisa Liu, Noah~A. Smith, Daniel
  Khashabi, and Hannaneh Hajishirzi. 2023.
\newblock \href {https://doi.org/10.18653/v1/2023.acl-long.754} {Self-instruct:
  Aligning language models with self-generated instructions}.
\newblock In \emph{Proceedings of the 61st Annual Meeting of the Association
  for Computational Linguistics (Volume 1: Long Papers)}, pages 13484--13508.
  Association for Computational Linguistics.

\bibitem[{Yang et~al.(2026)Yang, Zhang, Jian, Li, Guo, Feng, and
  Lu}]{yang-etal-2026-temporal}
Zhen Yang, Xinyue Zhang, Ping Jian, Chengzhi Li, Zhongbin Guo, Jiaping Feng,
  and Wenpeng Lu. 2026.
\newblock \href {https://doi.org/10.18653/v1/2026.findings-acl.123} {Temporal
  token matters: Investigating and interpreting the consistency of temporal
  ordering in large language models}.
\newblock In \emph{Findings of the Association for Computational Linguistics:
  ACL 2026}, pages 2577--2596.

\bibitem[{Yu et~al.(2016)Yu, Poirson, Yang, Berg, and Berg}]{yu2016}
Licheng Yu, Patrick Poirson, Shan Yang, Alexander~C. Berg, and Tamara~L. Berg.
  2016.
\newblock \href {https://arxiv.org/abs/1608.00272} {Modeling context in
  referring expressions}.
\newblock In \emph{Computer Vision -- ECCV 2016}, pages 69--85. Springer.

\bibitem[{Yu et~al.(2024)Yu, Xu, Weston, and Kulikov}]{yu2024distilling}
Ping Yu, Jing Xu, Jason Weston, and Ilia Kulikov. 2024.
\newblock \href {https://arxiv.org/abs/2407.06023} {Distilling system 2 into
  system 1}.
\newblock \emph{Preprint}, arXiv:2407.06023.

\bibitem[{Zelikman et~al.(2022)Zelikman, Wu, Mu, and
  Goodman}]{zelikman2022star}
Eric Zelikman, Yuhuai Wu, Jesse Mu, and Noah~D. Goodman. 2022.
\newblock \href {https://arxiv.org/abs/2203.14465} {{STaR}: Bootstrapping
  reasoning with reasoning}.
\newblock In \emph{Advances in Neural Information Processing Systems},
  volume~35.

\bibitem[{Zeno et~al.(2025)Zeno, Jedidi, and Gomez}]{zeno2025}
Giselle Zeno, Nour Jedidi, and Steven~R. Gomez. 2025.
\newblock \href
  {https://openaccess.thecvf.com/content/CVPR2025W/BEAM/html/Zeno_Choosing_Right_from_Wrong_A_Closer_Look_at_Selection_Bias_CVPRW_2025_paper.html}
  {Choosing \textquoteleft right\textquoteright{} from wrong: A closer look at
  selection bias in spatial multiple-choice questions in large multimodal
  models}.
\newblock In \emph{Proceedings of the IEEE/CVF Conference on Computer Vision
  and Pattern Recognition Workshops}.

\end{thebibliography}
\appendix
\section{Data and settings}
\label{app:data}

\paragraph{Before/after.}
We start from the RefCOCO photographs whose descriptions contain a position word (\emph{left, leftmost, right, rightmost, middle, center, centre}). We keep a photograph if two of its descriptions identify different objects and match in every other word, ignoring case and punctuation. All 73 such photographs are used. Each has three (63) or four (10) candidate objects of one category. Their centers differ by at least 8\% of the image width for three candidates and 5\% for four. In each instruction the two descriptions appear in quotation marks, and we write the rest of the sentence.

\paragraph{Free instructions.}
The model is \texttt{gpt-6.3-astra}. It receives six photographs per request, each with one object marked P and the other Q, and writes four instructions per photograph, two with P first and two with Q first. It is asked to write what a person would really say, to vary the sentence structure, the way the order is expressed and the actions, to describe each object well enough to find it among similar objects, and never to mention the marks. It also returns the words that describe P and Q. The instructions have 24 words on average. For the check, a separate request shows the same photographs and the instructions in random order without the intended order, and asks which object is handled first and which second, with \emph{unclear} as a third answer.

\paragraph{Three or four objects.}
From 5,864 COCO training images we select photographs with three or four objects that lie side by side or one above the other. For each of these two directions (axes) there are 96 photographs with three objects and 64 with four. Each named category occurs once, each box covers at least 1\% of the image, and no box covers a group of objects. Adjacent centers differ by at least 8\% of the image extent for three objects and 5\% for four. We permute the positions so that every position is requested equally often. Three and four positions on two axes give 224 instructions. Every instruction is combined with every photograph of the same axis and number of objects, which gives 17,408 combinations per model. The comparison with Direct uses one instruction per photograph. We weight the four combinations of size and axis equally.

\paragraph{Household steps.}
We take steps from ALFRED \citep{shridhar2020alfred} in which a single \emph{before} or \emph{after} joins two actions that we can match to the recorded actions. 205 come from the training and 20 from the validation split. For state changes such as cooling we use a related event, such as closing the refrigerator.

\paragraph{PFN-PIC.}
From 420 PFN-PIC training images, 378 have two objects in the same starting quadrant with the same destination tray and at least two requests each. We sample 120. From each request we take the part before the second action and remove the verb at its beginning, such as \emph{grab} or \emph{pick up}. For each object we use the first of its two requests that starts with a verb. In one of the 120 photographs, an object has no such request, which leaves 119. The object that is named first changes from photograph to photograph and from kind to kind. When the model reads by choosing between the two descriptions (\textbf{Choose}, Appendix~\ref{app:three}), we ask two versions of the question, each with both orders of the options.

\paragraph{Models.}
Images are resized to at most $448^2$ pixels for Qwen3-VL. All models use 16-bit weights (bfloat16) except Qwen3-VL 32B, whose language model uses 4-bit weights in the NF4 format \citep{dettmers2023qlora}. Boxes are generated greedily with at most 32 tokens, or 140 tokens when the model first writes both descriptions in the same call. For multiple-choice questions we compare the scores (logits) of the answer letters and split ties equally.

\paragraph{Scores for choosing.}
In Choose, the model answers with the letter of an option. Let $n$ be the number of options. We ask two versions of the question and rotate the options through all $n$ places for each, which gives $2n$ prompts. With two options, this makes four prompts. The score of an option is the mean of its logits over these prompts, and the model's choice is the option with the highest score.

\paragraph{Scores for pairs of objects.}
For objects $i<j$, let $g_{ij}(I)$ be the logit of $i$ minus that of $j$ for photograph $I$, and let $I'$ be the mirrored photograph. We use $d_{ij}=\frac12(g_{ij}(I)-g_{ij}(I'))$ and choose the order that maximizes the sum of $d_{ij}$ over pairs in which $i$ precedes $j$ minus the sum over the other pairs.

\paragraph{Coordinate format.}
We also ran Qwen2.5-VL 7B \citep{bai2025a} on the before/after set of RefCOCO but leave it out of the averages. It was trained on pixel coordinates, whereas our prompt asks for coordinates from 0 to 1000. Its gap between the clauses is 6.51 points with our prompt but 74.32 when the prompt asks for pixels. With our prompt it finds both objects for 0.17\% of the instructions in Direct and 1.71\% with Two steps.

\section{Training of OrderFirst}
\label{app:train}

\paragraph{RefCOCO photographs.}
We take 4,000 photographs of the RefCOCO training split with two described objects of one category. None of them is a test photograph, and none belongs to the photographs with three or four objects. A photograph is kept if the two boxes of the model overlap by less than half (intersection over union), which holds for 3,784 photographs with the 2B, 3,827 with the 4B and 3,833 with the 8B model. For 600 of these photographs, GPT writes four free sentences each, with a request like the one for the test set but in other words. It is told that the reader sees neither the marks nor the order, so the words must express both. A sentence is kept if the box that the model finds for each description overlaps the marked object by at least half. This holds for 2,157, 2,255 and 2,245 of the 2,400 sentences. We hold out 130 photographs for development.

\paragraph{PFN-PIC.}
From PFN-PIC we remove the 120 sampled test photographs and every photograph whose small thumbnail correlates with one of them at 0.88 or more. Of the remaining 899 photographs, 80 are used for development and 796 for training, after we apply the same rule between these two. We pair described objects at random, up to eight pairs per photograph, and leave out descriptions that still name a destination.

\paragraph{Photo-swapped sentences.}
In 1,738 of the free sentences, both descriptions can be cut out and the rest names no position or size that would fit only the original objects. We replace the two descriptions with those of two objects in another photograph.

\paragraph{Sentences with a place.}
A program joins two actions from a list, such as \emph{put A in B}, \emph{move A to the left} and \emph{pick up A}, with words such as \emph{then}, \emph{first}, \emph{before} and \emph{after}. In half of these sentences the first object is put in, on or next to the second one. In the others the place is another object in the photograph or a common one such as \emph{the tray}.

\paragraph{Examples in one step.}
Each optimization step uses four photographs. The first is a RefCOCO photograph with two templates and two other sentences, each of which is a photo-swapped sentence or a sentence with a place with equal probability, the second a RefCOCO photograph with its own free sentences, and the other two are PFN-PIC photographs. For these we draw up to four pairs of objects and write a sentence with a place (50\%), a photo-swapped sentence (35\%) or a template (15\%) for each. We ask for the first and the second object of every instruction. In the RefCOCO templates, the quotation marks around the descriptions are left out half of the time. The verb in the question is drawn from \emph{select}, \emph{handle}, \emph{pick up} and \emph{deal with}. For each photograph we add two examples of plain Locate.

\begin{table}[t]
\centering\small\setlength{\tabcolsep}{3pt}
\begin{tabular}{@{}lp{4.6cm}@{}}
\toprule
Base models & Qwen3-VL 2B, 4B, 8B Instruct\\
Trained part & LoRA in every language-model layer\\
Rank, $\alpha$, dropout & 64, 128, 0.05\\
Optimizer & AdamW, weight decay 0.01\\
Learning rate & $10^{-4}$, warm-up 50 steps, then linear to 5\%\\
Steps & 3,000, last step used\\
Batch & 4 photographs, about 40 examples\\
Gradient clipping & norm 1\\
Precision & bfloat16\\
Image size & at most $448^2$ pixels\\
Seeds & 0, 1, 2\\
Software & PyTorch 2.11, Transformers 5.8, PEFT 0.19\\
Hardware & one NVIDIA RTX PRO 6000 (96 GB)\\
\bottomrule
\end{tabular}
\caption{Training settings of OrderFirst, the same for all three model sizes.}
\label{tab:hyper}
\end{table}

\paragraph{Settings.}
Table~\ref{tab:hyper} lists the settings, and our code for data generation, training and evaluation will be released. The answer that the model learns has the form \texttt{312, 96, 540, 455]\}} followed by the end token, and the loss is the one in Equation~\ref{eq:loss}. The three runs of a model differ in the random seed, which controls the initial adapters and the order and mixture of the examples. In Table~\ref{tab:labels}, the rows other than Known order and OrderFirst are single runs with seed 0. We chose the rank, the number of steps, the boxes for PFN-PIC and the share of sentences with a place with the 4B model. For this we used 680 development instructions, 200 on RefCOCO and 480 on PFN-PIC, and 470 more that name a place. One run takes about one to seven hours, depending on the size of the model and the load of the GPU.

\paragraph{Other training data (Table~\ref{tab:labels}).}
The models in the five middle rows use RefCOCO photographs only, with templates and free sentences but no photo-swapped sentences or sentences with a place, rank 16 and 1,200 steps. For \emph{own two steps}, the untrained 4B model reads every training instruction and locates what it has copied, and this box is the answer. With only templates or only free sentences, both photographs of a step come from the same source. The models in the last two rows use all training data and the settings above (rank 64, 3,000 steps). For \emph{own boxes}, the untrained model also finds the objects in PFN-PIC. \emph{RefCOCO boxes} replaces the boxes that the model finds with those annotated in RefCOCO. All rows except \emph{own two steps} use the known order.

\paragraph{DROID.}
We keep one scene per recording session with the same objects. For each object we use the box that agrees best with those of the other annotators. The question uses the verb \emph{handle}.

\section{Prompts}
\label{app:prompts}

\begin{itemize}[leftmargin=*]\itemsep1pt
\item \textbf{Direct, two objects.} \emph{Locate the object to select first according to this instruction. Return one bounding box in JSON format with key bbox\_2d and value [x\_min, y\_min, x\_max, y\_max], in coordinates from 0 to 1000. Instruction: \ldots} The second question replaces \emph{first} with \emph{second}. We write the beginning of the answer, \texttt{\{"bbox\_2d":\ [}, and the model continues with the four numbers.
\item \textbf{Read, two objects.} \emph{Which object must be selected first? Copy its description exactly from the instruction. Return only the description, without quotes. Instruction: \ldots}
\item \textbf{Writing the order in the same call.} \emph{Locate the object to select first according to this instruction. First copy from the instruction the description of the object that must be selected first on one line and that of the object that must be selected second on the next line. Then return the box of the object to select first.} The sentence on the bounding box and the instruction follow as in Direct. We do not write the beginning of the answer.
\item \textbf{Locate, two objects.} \emph{Locate the object described below.} The sentence on the bounding box follows as above, and then \emph{Expression:} with the copied description.
\item \textbf{Read, three or four objects.} \emph{Process all the listed objects one at a time. Which one goes first? Instruction: \ldots} The second version of the question is \emph{Which of these should be selected first?} The answer options follow, and then \emph{Answer with one letter only.}
\item \textbf{Locate, three or four objects.} \emph{Which object's center is farther to the left in the image?} or \emph{higher up}, with two objects as options.
\item \textbf{Household steps.} \emph{Which of the two indicated actions must happen earlier?} and \emph{Of these two actions, which one is performed first?}, each with both orders of the options.
\item \textbf{PFN-PIC.} The prompts for Direct, Read and Locate are those for two objects. Choosing the first object uses the prompts for three or four objects.
\item \textbf{Writing the free instructions (GPT-6.3).} \emph{You see 6 photographs (\ldots). In each one, two objects are marked: P (red box) and Q (blue box). Imagine you are a person asking a helper or robot in that scene to do something with these two objects, one after the other. For each photograph write four instructions: two in which P is handled first and Q second (order ``PQ''), and two in which Q is handled first and P second (order ``QP''); for each order, one instruction that mentions the objects in the order they are handled and one that mentions the object handled later first. Write what a person would really say. Vary the sentence structure, the way the order is expressed and the actions across instructions and photographs, and do not reuse one pattern. Every instruction must make the order clear on its own and must describe each object well enough to find it among similar objects. The boxes and the letters P and Q are not visible to the helper, so never mention them, the marks or colours of the boxes. Do not use tools. Also return P\_words and Q\_words: the exact words in the instruction that describe P and Q.}
\item \textbf{Writing the free sentences for training (GPT-6.3).} \emph{6 photographs are attached (\ldots). Two things are outlined in each: P in red and Q in blue. We need English requests that involve both things in a definite sequence. Give four requests per photograph: two where P comes first (order ``PQ'') and two where Q comes first (order ``QP''). Within each pair, let one request name the first thing first, and let the other name the second thing first. Across the whole set, cover many different ways in which people make a sequence clear: single sentences and several short ones, conditions, corrections, lists with a remark about the direction, what must already be done or must still wait, ordinal words, and so on. Change the wording, length and tone each time. The sequence must be unambiguous, and each thing must be described so that it can be told apart from similar things nearby. The reader sees the plain photograph only, so do not refer to P, Q, outlines or their colours. Do not use tools. In P\_words and Q\_words, copy the words of the request that describe P and Q.}
\item \textbf{Checking the free instructions (GPT-6.3).} \emph{You see 6 photographs (\ldots). In each one, two objects are marked P (red box) and Q (blue box). Each line below gives an image id, a number and an instruction about that photograph. For each line, decide which marked object the instruction says to handle first and which second. Answer ``unclear'' if the order is not clear or a description does not single out one of the marked objects. Do not use tools.}
\end{itemize}

\section{Household steps}
\label{app:house}

\begin{table}[t]
\centering\small
\setlength{\tabcolsep}{4pt}
\begin{tabular*}{\linewidth}{@{\extracolsep{\fill}}lrrrr@{}}
\toprule
& \multicolumn{2}{c}{Original step} & \multicolumn{2}{c}{Word left blank}\\
\cmidrule(lr){2-3}\cmidrule(l){4-5}
Model & \emph{before} & \emph{after} & \emph{before} & \emph{after}\\
\midrule
Q3 2B & 99.48 & 87.88 & 92.45 & 3.03 \\
Q3 4B & 99.48 & 96.97 & 99.48 & 3.03 \\
Q3 8B & 99.48 & 100.00 & 99.48 & 9.09 \\
Q3 32B & 99.48 & 100.00 & 98.96 & 6.06 \\
Gemma 12B & 99.48 & 100.00 & 98.44 & 9.09 \\
\midrule
Mean & 99.48 & 96.97 & 97.76 & 6.06 \\
\bottomrule
\end{tabular*}
\caption{Household steps (ALFRED, text only): accuracy (\%) in choosing the action that happens earlier, for 192 steps with \emph{before} and 33 with \emph{after}. On the right, the word \emph{before} or \emph{after} is replaced with a blank.}
\label{tab:alfred}
\end{table}

To test reading without photographs, we take 225 steps from the household instructions of ALFRED \citep{shridhar2020alfred} in which \emph{before} (192) or \emph{after} (33) joins two actions. The model reads the step and chooses the action that happens earlier.

The models find the earlier action in 99.48\% of the steps with \emph{before} and 96.97\% of those with \emph{after} (Table~\ref{tab:alfred}). If we replace the word with a blank, accuracy stays at 97.76\% for the \emph{before} steps but drops to 6.06\% for the \emph{after} steps. Without the word, the models answer as if it were \emph{before}, so with the word they do use it.

\section{Where the errors of Two steps come from}
\label{app:errors}

Table~\ref{tab:errors} shows where Two steps goes wrong. Reading from the text alone already favors the main clause, by 33.70 points. Two steps has almost the same gap (35.65), about half of that of Direct (66.82), so on average what is left of the preference comes from the reading step. In line with this, most instructions for which Two steps misses an object were misread.

\begin{table}[t]
\centering\small\setlength{\tabcolsep}{1.5pt}
\begin{tabular*}{\linewidth}{@{\extracolsep{\fill}}lrrrrr@{}}
\toprule
& \multicolumn{3}{c}{Gap (points)} & \multicolumn{2}{c}{Errors of Two steps}\\
\cmidrule(lr){2-4}\cmidrule(l){5-6}
Model & Read & Direct & Two steps & Misread & Not located\\
\midrule
Q3 2B & 67.29 & 78.42 & 62.50 & 70.03 & 2.23 \\
Q3 4B & 31.85 & 72.77 & 28.42 & 35.62 & 6.68 \\
Q3 8B & 9.42 & 73.12 & 29.62 & 38.53 & 3.94 \\
Q3 32B & 40.41 & 69.52 & 40.92 & 45.03 & 2.91 \\
Gemma 12B & 19.52 & 40.24 & 16.78 & 36.47 & 14.90 \\
\midrule
Mean & 33.70 & 66.82 & 35.65 & 45.14 & 6.13 \\
\bottomrule
\end{tabular*}
\caption{Before/after (RefCOCO): where the errors come from. Gap is the accuracy when the correct object is in the main clause minus the accuracy when it is in the temporal clause, for reading alone (copying the description from the text), for Direct and for Two steps. The right side splits the instructions (\%) for which Two steps misses an object into those that the model misread and those that it read correctly but did not locate.}
\label{tab:errors}
\end{table}

\paragraph{Reading with the photograph.}
In Table~\ref{tab:photo} the models receive the same request to copy a description twice, once with the text alone and once with the photograph added. With the photograph, all three models read fewer instructions correctly and favor the main clause more. On average the share read correctly falls by 25.40 points [23.40, 27.34].

\begin{table}[t]
\centering\small\setlength{\tabcolsep}{2pt}
\begin{tabular*}{\linewidth}{@{\extracolsep{\fill}}lrrrrrr@{}}
\toprule
& \multicolumn{2}{c}{Read correctly} & \multicolumn{2}{c}{Gap in reading} & \multicolumn{2}{c}{Both found}\\
\cmidrule(lr){2-3}\cmidrule(lr){4-5}\cmidrule(l){6-7}
Model & Text & Photo & Text & Photo & Two & One call\\
\midrule
Q3 2B & 29.79 & 11.99 & 67.29 & 84.59 & 27.74 & 13.87 \\
Q3 4B & 64.38 & 25.00 & 31.85 & 50.17 & 57.71 & 40.24 \\
Q3 8B & 56.16 & 37.16 & 9.42 & 51.20 & 57.53 & 44.01 \\
\midrule
Mean & 50.11 & 24.71 & 36.19 & 61.99 & 47.66 & 32.71 \\
\bottomrule
\end{tabular*}
\caption{Before/after (RefCOCO): reading from the text alone (Text) and with the photograph added (Photo). Read correctly is the share (\%) of instructions for which the model copies both descriptions correctly, and the gap is in points. Both found (\%) compares Two steps (Two) with writing both descriptions before the box in one call.}
\label{tab:photo}
\end{table}

\paragraph{Correct descriptions.}
Table~\ref{tab:given} shows how well a model finds both objects when it is given their correct descriptions, so that it does not have to work out the order. The untrained models then find far more than with Two steps. OrderFirst finds about as many from the instruction alone as with the correct descriptions, so its remaining errors are mostly errors in locating. This holds on RefCOCO, PFN-PIC and DROID. Training also improves locating on PFN-PIC, but hardly changes it on RefCOCO and DROID.

Reading matters on the free instructions as well. When the untrained models copy the descriptions from the text alone, they name the correct two objects, possibly in fewer words, for 39.45\% of the free instructions. The share is 72.64\% when the earlier object is mentioned first and 6.09\% otherwise. On the instructions read correctly in this sense, Direct finds both objects for only 9.00\%, and Two steps for 60.27\%.

\begin{table}[t]
\centering\small\setlength{\tabcolsep}{2pt}
\begin{tabular*}{\linewidth}{@{\extracolsep{\fill}}lrrrrr@{}}
\toprule
& \multicolumn{2}{c}{RefCOCO} & \multicolumn{2}{c}{PFN-PIC} & DROID\\
\cmidrule(lr){2-3}\cmidrule(lr){4-5}
& B/A & Free & B/A & Free & \\
\midrule
Two steps & 47.66 & 37.33 & 9.87 & 19.05 & 43.55 \\
\quad Description given & 90.87 & 95.66 & 24.37 & 47.62 & 65.32 \\
\midrule
OrderFirst & 92.47 & 94.94 & 42.66 & 65.03 & 65.59 \\
\quad Description given & 91.63 & 95.21 & 42.77 & 66.46 & 63.98 \\
\bottomrule
\end{tabular*}
\caption{Share (\%) of instructions for which both objects are found, compared with giving the same model the correct descriptions. Means over the 2B, 4B and 8B models. Two steps uses the untrained models. B/A: before/after.}
\label{tab:given}
\end{table}

\section{Three or four objects}
\label{app:three}

\paragraph{Instructions.}
These instructions come in pairs that differ in a few words but require a different first object, for example
\begin{enumerate}[label=(\arabic*),leftmargin=*]\itemsep0pt\parskip0pt
\item Select the leftmost object \emph{before} selecting the middle object. Then handle the rightmost object.
\item Select the leftmost object \emph{after} selecting the middle object. Then handle the rightmost object.
\end{enumerate}
The leftmost object comes first in (1) and the middle object in (2). We ask only for the first object. A model that ignores \emph{before} and \emph{after} gives the same answer twice and is wrong once. Table~\ref{tab:language} shows the eight kinds of pairs. We pair the instructions with 320 COCO photographs \citep{lin-etal-2014-coco} in which three or four different objects lie side by side or one above the other. The model is given the names of the objects, such as \emph{couch}, in random order and chooses among them.

\paragraph{Reading by choosing.}
With three or four objects the model does not copy a description but chooses one. The question comes with options, such as \emph{A.\ middle bear} and \emph{B.\ right bear}, and the model answers with a letter. We call this \textbf{Choose}, and reading as in Section~\ref{sec:copy} \textbf{Copy}. With Choose the model cannot miscopy a description, but we must know the possible objects beforehand. A model may also favor option A whatever the instruction says, and its answer can depend on the order of the options \citep{pezeshkpour-hruschka-2024-large,zeno2025}. We therefore ask again with the options in another order and average the scores of each option.

\paragraph{Locating by position.}
These instructions name objects by their position, such as \emph{the leftmost object}. To find the object at the requested position, we show the photograph and ask for every pair of objects which one is further left (or higher up). We ask again with the mirrored photograph, where the correct answer reverses \citep{ma2025,cui2026}, and combine the two answers. If the model prefers one of the two objects whatever the photograph shows, this preference cancels out. From the answers for all pairs we choose the order of the objects that agrees with them best \citep{dwork2001}, and take the object at the requested position.

\begin{table*}[t]
\centering\small
\setlength{\tabcolsep}{3pt}
\begin{tabular*}{\textwidth}{@{\extracolsep{\fill}}lp{7.2cm}lrrrr@{}}
\toprule
& & & \multicolumn{2}{c}{Three or four objects} & \multicolumn{2}{c}{PFN-PIC}\\
\cmidrule(lr){4-5}\cmidrule(l){6-7}
& & & & Pair & \multicolumn{2}{c}{Both read}\\
\cmidrule(l){6-7}
Kind & Pair of instructions & First & \makebox[1.35cm][r]{Read} & \makebox[1.35cm][r]{found} & Copy & Choose\\
\midrule
Temporal clause & Select A \emph{before / after} selecting B. & A / B & 98.12 & 65.99 & 57.56 & 97.69 \\
Fronted clause & \emph{After / Before} you choose A, choose B. & A / B & 99.38 & 67.65 & 65.97 & 100.00 \\
Turn & Give A the \emph{first / second} turn and B the \emph{second / first} turn. & A / B & 89.79 & 55.02 & 40.55 & 83.61 \\
Negation & With A and B, do not pick the \emph{latter / former} one first. Pick the other one first and finish this pair. & A / B & 92.50 & 58.75 & 67.02 & 98.11 \\
Correction & I meant to pick A \emph{second / first}. Actually, select it \emph{before / after} B. & A / B & 94.17 & 59.89 & 29.62 & 97.06 \\
State & When you select A, B must \emph{still be unselected / already have been selected}. & A / B & 77.40 & 36.78 & 20.38 & 50.95 \\
List order & Here are the targets, A, B and C. Select them in \emph{the order I named them / reverse order}. & A / C & 65.00 & 27.46 & 72.90 & 80.67 \\
Chain & Work through these targets, A, B and C. Each one must be selected \emph{before / after} the next one listed. & A / C & 40.83 & 0.85 & 0.21 & 21.53 \\
\midrule
Mean &  &  & 82.15 & 46.55 & 44.28 & 78.70 \\
\bottomrule
\end{tabular*}
\caption{The eight kinds of pairs. Results on three or four objects (COCO) are averaged over the five models, and those on PFN-PIC (Appendix~\ref{app:robot}) over the four Qwen3-VL models. A, B and C stand for position words such as \emph{the leftmost object}, and on PFN-PIC for descriptions of objects. First gives the correct first object for the two instructions of a pair. On PFN-PIC, list order and chain name only A and B, so the first object there is A / B. Read is the share (\%) of instructions that the model reads correctly from the text. Pair found is the share of pairs for which it then finds the correct object in the photograph for both instructions, and Both read the share of pairs for which it reads both correctly, by copying (Copy) or by choosing (Choose). With three or four objects, the first six kinds continue with \emph{Then handle C}.}
\label{tab:language}
\end{table*}

\begin{table}[t]
\centering\small\setlength{\tabcolsep}{3pt}
\begin{tabular*}{\linewidth}{@{\extracolsep{\fill}}lrrrr@{}}
\toprule
& \multicolumn{2}{c}{One instruction} & \multicolumn{2}{c}{All pairs}\\
\cmidrule(lr){2-3}\cmidrule(l){4-5}
Model & Direct & Two steps & Read & Pair found\\
\midrule
Q3 2B & 32.68 & 56.97 & 64.97 & 29.98 \\
Q3 4B & 48.76 & 73.76 & 85.94 & 55.30 \\
Q3 8B & 47.53 & 70.05 & 84.96 & 53.89 \\
Q3 32B & 50.72 & 75.13 & 87.37 & 57.84 \\
Gemma 12B & 44.01 & 55.60 & 87.50 & 35.74 \\
\midrule
Mean & 44.74 & 66.30 & 82.15 & 46.55 \\
\bottomrule
\end{tabular*}
\caption{Three or four objects (COCO, 320 photographs): accuracy (\%) for each model. On the left, every photograph has one instruction, and both procedures answer the same ones. The last two columns cover all pairs of instructions in Two steps and are defined as in Table~\ref{tab:language}.}
\label{tab:three}
\end{table}

\paragraph{Overall result.}
With one instruction per photograph, Direct finds the first object for 44.74\% of the instructions. Two steps reaches 66.30\%, which is 21.56 points [17.40, 25.78] more (Table~\ref{tab:three}). All five models improve.

\paragraph{Which expressions the models read well.}
Table~\ref{tab:language} shows the results for each kind of instruction. From the text alone, the models read 82.15\% of all instructions correctly. In simple instructions with \emph{before} and \emph{after} (the temporal and the fronted clause) they read almost perfectly, and they also read more than 90\% correctly when the instruction uses negation or corrects itself. The errors that remain in these kinds come mostly from locating.

\paragraph{What remains hard.}
Two kinds stand out. In list order, such as \emph{Here are the targets, A, B and C. Select them in reverse order}, the models read only 65.00\% correctly. The chain is the hardest, with 40.83\%. Consider the instruction \emph{Work through these targets, A, B and C. Each one must be selected after the next one listed.} A has to wait for B, and B has to wait for C, so C must be selected first. The models read only 7.08\% of such instructions correctly and start with A for 74.58\% of them. In the kinds that they read well, the instruction relates two objects directly. In list order and the chain, they have to work out the order of the whole list from one general rule.

\section{Eight kinds of instructions on PFN-PIC}
\label{app:robot}

We put the two descriptions of each PFN-PIC photograph into the eight kinds of pairs in Table~\ref{tab:language}, for example \emph{Select the blue box before selecting the red bottle from the bottom left box.} This gives $119\times8\times2=1{,}904$ instructions, and we ask for the first object. The options in Choose are the two descriptions in the instruction.

\begin{table}[t]
\centering\small\setlength{\tabcolsep}{3pt}
\begin{tabular*}{\linewidth}{@{\extracolsep{\fill}}lrrr@{}}
\toprule
& & \multicolumn{2}{c}{Two steps}\\
\cmidrule(l){3-4}
Model & Direct & Copy & Choose\\
\midrule
Q3 2B & 1.47 & 7.67 & 11.40 \\
Q3 4B & 5.15 & 15.13 & 21.17 \\
Q3 8B & 10.19 & 17.12 & 23.63 \\
Q3 32B & 14.50 & 21.74 & 26.47 \\
Gemma 12B & 0.11 & 0.00 & 0.00 \\
\midrule
Mean, Q3 & 7.83 & 15.41 & 20.67 \\
\bottomrule
\end{tabular*}
\caption{PFN-PIC: share (\%) of pairs for which the model finds the first object in both instructions. In Two steps, the model reads by copying the description (Copy) or by choosing between the two descriptions (Choose). The mean is over the four Qwen3-VL models.}
\label{tab:human}
\end{table}

\paragraph{Overall result.}
With Direct, the Qwen3-VL models find the first object for both instructions of a pair for only 7.83\% of the pairs (Table~\ref{tab:human}). Two steps raises this to 15.41\%, by 7.59 points [3.41, 13.08] when the model copies the description. When the model chooses between the two descriptions, the share rises to 20.67\%, by 12.84 points [7.96, 18.51]. All four models improve either way.

These numbers are low because the objects are hard to find. A photograph shows many small objects, and the descriptions are often loose, as in \emph{the black color round shape object}. 

\paragraph{Where the gain comes from.}
Choose is 5.25 points [2.00, 9.01] better than Copy. Both locate in the same way, so the difference comes from reading. With Choose the models read both instructions correctly for 78.70\% of the pairs, and with Copy for 44.28\% (Table~\ref{tab:language}). Copy has the harder task, because it counts as read correctly only if the model reproduces the description word for word. Choose is therefore better when the candidates are known. Even with Choose, the chain (21.53\% of the pairs read correctly) and state (50.95\%) remain hard.

\begin{table}[t]
\centering\small\setlength{\tabcolsep}{3pt}
\begin{tabular*}{\linewidth}{@{\extracolsep{\fill}}lrrrr@{}}
\toprule
& & \multicolumn{2}{c}{Two steps} & Order-\\
\cmidrule(lr){3-4}
Kind & Direct & Copy & Choose & First\\
\midrule
Temporal clause & 2.80 & 21.57 & 23.25 & 42.58 \\
Fronted clause & 14.57 & 19.89 & 23.81 & 42.95 \\
Turn & 1.96 & 11.48 & 19.89 & 42.58 \\
Negation & 11.20 & 19.89 & 23.11 & 24.84 \\
Correction & 6.72 & 12.32 & 23.53 & 38.66 \\
State & 0.84 & 2.52 & 11.48 & 26.99 \\
List order & 6.16 & 18.77 & 17.51 & 32.59 \\
Chain & 0.56 & 0.00 & 7.28 & 21.66 \\
\midrule
Mean & 5.60 & 13.31 & 18.73 & 34.10 \\
\bottomrule
\end{tabular*}
\caption{PFN-PIC: share (\%) of pairs for which the model finds the first object in both instructions, for each kind in Table~\ref{tab:language}. Means over the 2B, 4B and 8B models, for OrderFirst with three runs each.}
\label{tab:humankinds}
\end{table}

\paragraph{Choosing is better than Direct for every kind of instruction.}
Table~\ref{tab:humankinds} splits the results by kind. Compared with Direct, Choose is better for all eight kinds, and Copy is better for all except the chain. With Choose, the results are best for the temporal clause, the fronted clause, negation and correction. In these kinds it reads at least 97.06\% of the pairs correctly (Table~\ref{tab:language}), so what limits the models is finding the objects.

\paragraph{Gemma.}
Gemma 3 12B finds the first object for both instructions in only 0.11\% of the pairs with Direct and in none with the other procedures (Table~\ref{tab:human}). The reason is that it does not give precise locations. On the before/after photographs of RefCOCO with the correct description, the overlap of its box with the annotated one (intersection over union) has a median of only 0.26, against 0.93 for Qwen3-VL 32B. This is too imprecise for small objects.

\section{Results for each model}
\label{app:models}

Table~\ref{tab:each} gives the results of Table~\ref{tab:temporal} for each model. For every model and every kind of sentence, accuracy is higher when the correct object is in the main clause. The first object of \emph{After selecting X, select Y} is in the temporal clause but is found more often than in the other sentences of this type. The larger Qwen3-VL models find it more often, from 17.81\% at 2B to 84.25\% at 32B.

\begin{table*}[t]
\centering\small\setlength{\tabcolsep}{4pt}
\begin{tabular*}{\textwidth}{@{\extracolsep{\fill}}lrrrrrrrr@{}}
\toprule
& \multicolumn{4}{c}{First object} & \multicolumn{4}{c}{Second object}\\
\cmidrule(lr){2-5}\cmidrule(l){6-9}
Model & X before Y & X after Y & Before X, Y & After X, Y & X before Y & X after Y & Before X, Y & After X, Y\\
\midrule
Q3 2B & 95.21 & 5.48 & 93.15 & 17.81 & 8.90 & 80.82 & 2.74 & 79.45 \\
Q3 4B & 95.21 & 17.81 & 95.21 & 38.36 & 2.74 & 70.55 & 2.05 & 91.10 \\
Q3 8B & 95.21 & 9.59 & 95.89 & 64.38 & 4.79 & 89.73 & 1.37 & 91.78 \\
Q3 32B & 96.58 & 2.74 & 96.58 & 84.25 & 7.53 & 93.15 & 7.53 & 93.84 \\
Gemma 12B & 77.40 & 34.25 & 84.25 & 66.44 & 12.33 & 50.68 & 7.53 & 69.18 \\
\midrule
Mean & 91.92 & 13.97 & 93.01 & 54.25 & 7.26 & 76.99 & 4.25 & 85.07 \\
\bottomrule
\end{tabular*}
\caption{Before/after (RefCOCO): accuracy (\%) of Direct for each model and each kind of instruction.}
\label{tab:each}
\end{table*}

Table~\ref{tab:pfngap} gives the accuracy of Direct for each clause on PFN-PIC.

\begin{table}[ht]
\centering\small
\begin{tabular*}{\linewidth}{@{\extracolsep{\fill}}lrrr@{}}
\toprule
Model & Main & Temporal & Gap\\
\midrule
Q3 2B & 41.07 & 7.67 & 33.40 \\
Q3 4B & 41.07 & 12.71 & 28.36 \\
Q3 8B & 49.58 & 15.76 & 33.82 \\
Q3 32B & 56.09 & 18.28 & 37.82 \\
\midrule
Mean & 46.95 & 13.60 & 33.35 \\
\bottomrule
\end{tabular*}
\caption{Before/after (PFN-PIC): accuracy (\%) of Direct per question when the correct object is in the main or in the temporal clause, and the gap between the two in points. The mean is over the four Qwen3-VL models.}
\label{tab:pfngap}
\end{table}
\end{document}